\documentclass[10pt,twocolumn,letterpaper]{article}
\usepackage[margin=0.75in,columnsep=0.25in]{geometry}
\usepackage{times}
\usepackage{latexsym}
\usepackage[T1]{fontenc}
\usepackage[utf8]{inputenc}
\usepackage{microtype}
\usepackage[round,authoryear]{natbib}
\usepackage{booktabs}
\usepackage{tabularx}
\usepackage{multirow}
\usepackage{amsmath,amssymb}
\usepackage{graphicx}
\usepackage{tikz}
\usetikzlibrary{positioning,arrows.meta,fit,calc,backgrounds}
\usepackage{xcolor}
\PassOptionsToPackage{hyphens}{url}
\usepackage{hyperref}
\hypersetup{
    colorlinks=true,
    linkcolor=blue!60!black,
    citecolor=blue!60!black,
    urlcolor=blue!60!black
}

\newcommand{\cnm}{\textsc{CNM}}
\newcommand{\asl}{AnySimLite}

\title{\textbf{One Encoder, Many Nuances: Adding On-Device Text Classification Tasks in Closed Form}}

\author{
  Sayan Rakshit\\
  \texttt{sayan1by2@gmail.com}
}

\date{}

\begin{document}
\maketitle

\begin{abstract}
On-device virtual assistants run dozens of lightweight text classifiers---spanning intent detection, topic routing, sentiment analysis, and spam filtering---and the standard engineering solution is to train, store, and maintain one separate neural model per task. In this paper, we show that a single \emph{vocabulary-free} encoder of 1.1\,MB can serve all of them simultaneously and extend to brand-new tasks without a single gradient step. Each task owns a 1\,KB low-rank similarity lens; when a new task arrives, its lens is solved in closed form from just 20 labelled examples per class. The central technical obstacle is that a compact hashed encoder knows nothing about words absent from its initial training tasks. We overcome this bottleneck by pre-filling the shared hash table via sparse least squares against a sentence-embedding teacher's word vectors, and then distilling that teacher over a general English corpus during multi-task training. Across eight public benchmarks, one shared encoder matches or outperforms eight separate \asl{} models (93.1 vs.\ 92.1 average over the seven classification tasks) while cutting total storage across all eight tasks from 7,960 to 1,096\,KB. Added from 20 shots per class, unseen tasks come within about one point of a TF-IDF classifier trained on the same shots and substantially outperform per-task neural models trained from scratch, while trailing a $7\times$ larger static embedding model. On spoken utterances (SLURP transcribed with Whisper), an ASR-invariance objective improves intent accuracy across every word-error-rate band. Finally, we present an honest baseline audit showing that simple TF-IDF classifiers beat several published tiny-model numbers when per-task memory is unconstrained, and we release code that reproduces every table on a single free GPU. \footnote{\url{https://github.com/SayanRakshit/cnm}}
\end{abstract}

\section{Introduction}

Modern mobile devices execute dozens of natural language classification tasks locally on the CPU to preserve user privacy, avoid network latency, and operate offline: deciding whether an incoming message is spam, detecting flight notifications, scoring product review sentiment, or routing spoken voice commands. Because flash storage, RAM, and cache budgets are tightly shared across background services, deploying even megabyte-scale models per task quickly becomes prohibitive.

\begin{figure*}[t]
    \centering
    \includegraphics[width=\textwidth]{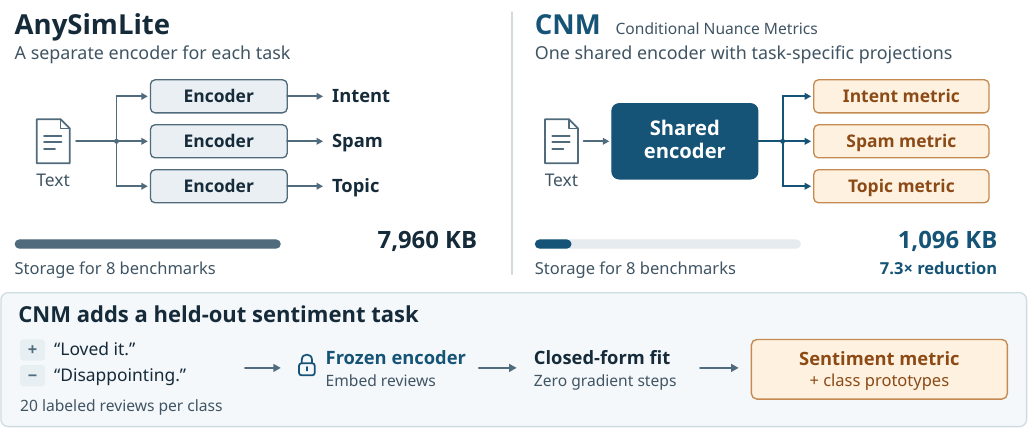}
    \caption{AnySimLite uses a separate encoder for each task, while
    CNM shares one encoder across tasks and uses task-specific projections.
    Across eight benchmarks, our AnySimLite baseline uses 7,960\,KiB
    of model storage and CNM uses 1,096\,KB, a $7.3\times$ reduction.
    To add a held-out sentiment task, CNM keeps the encoder frozen and
    uses 20 labeled reviews per class to fit a projection in closed form
    and compute class prototypes.}
    \label{fig:cnm-teaser}
\end{figure*}

\asl{} \citep{ghosh2026anysimlite} represents a strong recent step in this space. Rather than predicting class logits directly, it frames classification as nuanced text similarity using a compact ($\sim$0.7\,MB) word-and-character encoder trained per task on hard contrastive pairs, paired at inference time with 20 stored exemplars per class. While accurate, this design remains fundamentally per-task: every new capability requires curating a task-specific vocabulary, running full backpropagation from scratch, and shipping another $\sim$0.7\,MB model onto the device.

In this work, we ask two foundational questions for tiny on-device NLP:
\begin{enumerate}
    \item Can \emph{one} shared encoder serve a diverse suite of text classification tasks without sacrificing accuracy?
    \item Can a brand-new task be added to that frozen encoder \emph{in closed form}, using only a handful of labelled examples and zero gradient updates?
\end{enumerate}

Our framework, \textbf{Conditional Nuance Metrics (\cnm{})}, answers both questions affirmatively. \cnm{} retains the lightweight hybrid architecture of \asl{} but removes per-task word dictionaries entirely by hashing word unigrams, bigrams, and character $n$-grams into a single shared embedding table. Instead of modifying the encoder for each downstream task, \cnm{} projects its general 64-dimensional utterance embedding $\phi(x) \in \mathbb{S}^{63}$ through a task-specific 1\,KB linear lens $W_t \in \mathbb{R}^{64 \times 16}$, defining task-conditioned similarity as:
\begin{equation}
    s_t(x, x') = \cos\!\left(W_t^\top \phi(x),\, W_t^\top \phi(x')\right).
\end{equation}
Base tasks available during initial training learn $W_t$ jointly alongside the shared encoder; unseen tasks compute $W_t$ analytically in milliseconds via regularized whitening and principal component analysis (\emph{whiten-PCA}).

A naive implementation of this architecture fails completely. Because a hashed encoder only updates table rows touched by tokens in its training data, words from an unseen domain map to arbitrary initial noise: adding AG\,News topic classification from 20 shots per class yields only 43\% accuracy, far below a simple TF-IDF classifier trained on the same 20 shots (62\%). Drawing inspiration from static-embedding distillation \citep{tulkens2024model2vec}, we bridge this vocabulary gap in two complementary stages. First, before neural training begins, we pre-fill the shared hash table by solving a sparse linear least-squares problem against a pretrained teacher's word vectors across 40k frequent English words (taking $\sim$10 seconds). Second, during multi-task training, we continuously distil the teacher over those 40k words alongside 120k short phrases and 120k Wikipedia sentences. Paired with a static mean-of-word-vectors pathway inside the encoder, 20-shot accuracy on unseen AG\,News rises from 43\% to 75--76\%.

\paragraph{Contributions.}
We summarize our contributions as follows:
\begin{itemize}
    \item \textbf{Shared vocabulary-free multi-task encoding:} We show that a single 1.1\,MB encoder paired with 1\,KB per-task projections matches or exceeds eight separate \asl{} models across eight public benchmarks while reducing total storage by $7\times$ (Table~\ref{tab:seen}).
    \item \textbf{Closed-form few-shot task addition:} We introduce an analytical \emph{whiten-PCA} adaptation procedure that adds new tasks from 20 shots per class without backpropagation, and we systematically ablate the LSQR initialization, general-corpus distillation, and static pathway that enable cross-domain transfer (Tables~\ref{tab:fewshot} and~\ref{tab:abl}).
    \item \textbf{Speech-error robustness:} We evaluate \cnm{} on real Whisper transcripts of SLURP spoken commands and show that an ASR-invariance alignment loss improves intent accuracy across every word-error-rate (WER) band (Table~\ref{tab:speech}).
    \item \textbf{Honest lexical baseline audit:} We report full-data and few-shot comparisons against TF-IDF and NB-SVM \citep{wang2012baselines}, demonstrating that classical lexical models still beat several published tiny-model figures whenever per-task storage is unconstrained.
\end{itemize}

\begin{table*}[t]
\centering\small
\begin{tabularx}{\textwidth}{l X X}
\toprule
\textbf{Design Dimension} & \textbf{\asl{} \citep{ghosh2026anysimlite}} & \textbf{\cnm{} (This Work)} \\
\midrule
Parameter sharing & One encoder per task ($\sim$700\,KB in the original report; 82--1,626\,KB in our reimplementation, growing with the task vocabulary) & One frozen 1.1\,MB encoder + 1\,KB matrix $W_t$ per task \\
Lexical representation & Fixed per-task word vocabulary + char channel & Vocabulary-free $2^{15} \times 32$ hash table (LSQR pre-filled) \\
General English knowledge & Learned solely from each task's training pairs & Continuous MiniLM distillation on words, phrases \& WikiText \\
Adding a brand-new task & Full dataset + backpropagation to train a new encoder & 20 shots/class + closed-form \emph{whiten-PCA} (0 gradient steps) \\
On-device class references & Stores all $\sim$20 exemplars/class ($20 \times 16$\,B per class in the original report) & Averages into 1 prototype/class ($16C$\,bytes) \\
\bottomrule
\end{tabularx}
\caption{Structural comparison between per-task \asl{} and shared-encoder \cnm{}. While \asl{} reuses the same network \emph{blueprint} across tasks, every task requires training and storing independent weights. \cnm{} freezes a single shared encoder and isolates task boundaries inside 1\,KB projections.}
\label{tab:arch_compare}
\end{table*}

\section{Background and Comparison with \asl{}}

\asl{} \citep{ghosh2026anysimlite} demonstrated that small encoders (roughly 0.4--0.7M parameters, $\sim$700\,KB in 8-bit quantization) can solve nuanced text classification by comparing query embeddings against $\sim$20 stored exemplars per class. To prevent the encoder from relying on superficial topic keywords, \asl{} clusters training texts and constructs ``hard'' negative pairs drawn 80\% from within the same topic cluster.

However, scaling \asl{} to a multi-task assistant exposes three structural bottlenecks, summarized in Table~\ref{tab:arch_compare}:
\begin{enumerate}
    \item \textbf{Linear storage growth:} Supporting $J$ tasks requires shipping $J$ separate neural networks and $J$ token vocabularies ($\approx 7.96$\,MB across the eight benchmarks in Table~\ref{tab:seen}).
    \item \textbf{No cross-task generalization:} Because each model is trained from scratch on a single narrow dataset, words outside that dataset's vocabulary remain unrepresented, making low-shot task addition impossible without full retraining.
    \item \textbf{Exemplar memory overhead:} Storing 20 separate 16-dimensional vectors per class scales linearly with both class count and shot count, whereas projecting onto a task-whitened subspace allows collapsing each class into a single centroid prototype.
\end{enumerate}

\cnm{} resolves all three bottlenecks by decoupling \emph{general semantic encoding} (handled once by a frozen 1.1\,MB shared backbone) from \emph{task-specific metric conditioning} (handled by 1\,KB projections $W_t$).

\begin{figure*}[t]
\centering
\includegraphics[trim=18mm 20mm 18mm 18mm, clip, width=\textwidth]{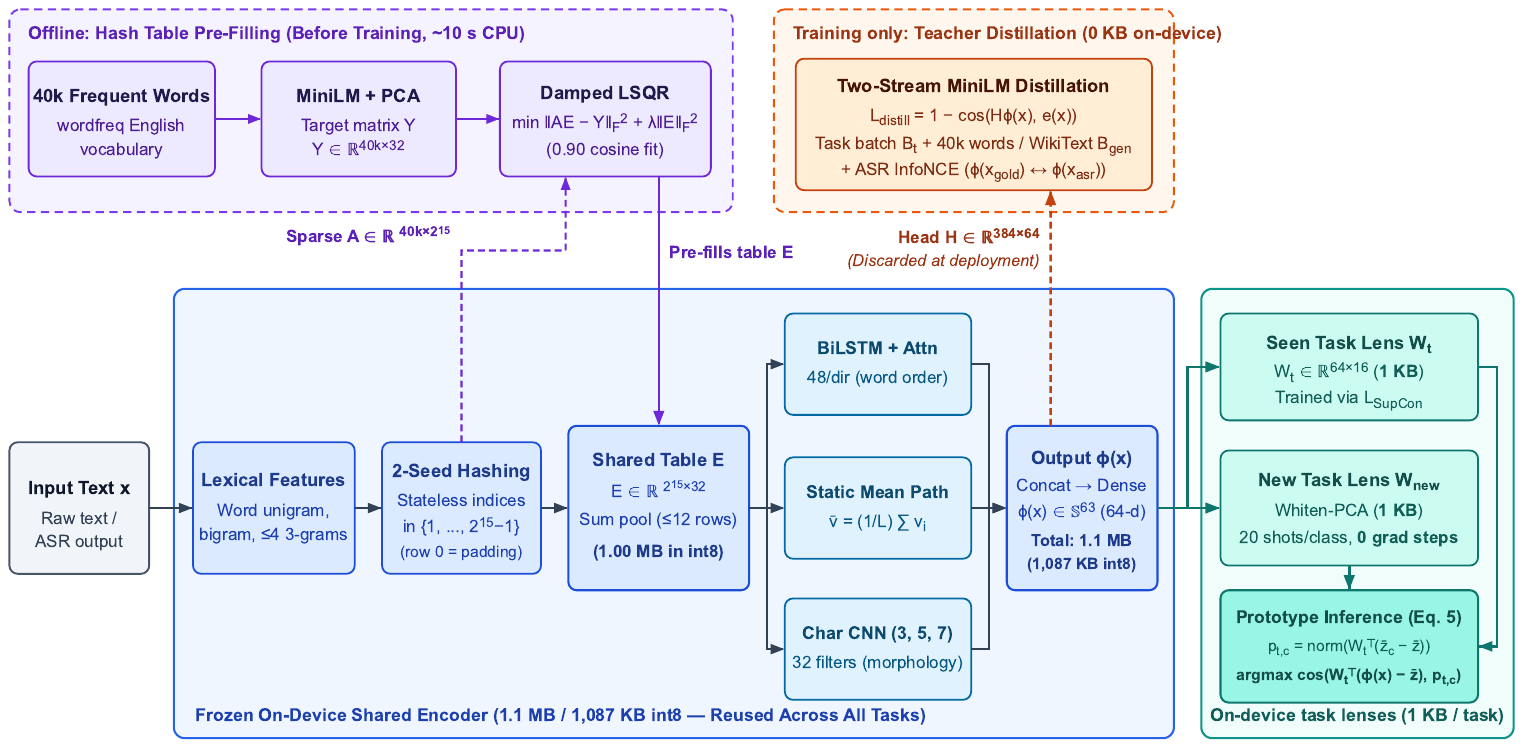}
\caption{Architecture and lifecycle of Conditional Nuance Metrics (CNM). Top-left: before training, the shared hash table $E$ is pre-filled via damped LSQR against PCA-compressed MiniLM embeddings of 40k frequent words. Bottom-left: input tokens are hashed via two fixed seeds into $E$ and processed by three parallel branches (BiLSTM, static mean path, and character CNN) to form a 64-d unit vector $\phi(x)$ (1.1 MB at one byte per weight), which is frozen after training. Top-right: two-stream distillation and ASR invariance align $\phi(x)$ with MiniLM through a temporary head $H$ (discarded prior to deployment). Bottom-right: each task attaches a 1 KB projection $W_t$, learned jointly for base tasks or computed in closed form via whiten-PCA for unseen tasks, classifying queries via nearest cosine prototype (Eq. 5).}

\label{fig:arch}
\end{figure*}

\section{Method}

Figure~\ref{fig:arch} illustrates the complete \cnm{} architecture across pre-training, multi-task optimization, closed-form task addition, and on-device inference.

\subsection{Shared Vocabulary-Free Hybrid Encoder}

To eliminate explicit word dictionaries without losing subword or multi-word phrasing signals, \cnm{} decomposes each input token $w_i$ into up to six symbolic features:
\begin{enumerate}
    \item The surface word unigram ($w_i$),
    \item The word bigram formed with the immediately preceding token ($w_{i-1}\_w_i$), and
    \item Up to four character 3-grams extracted from $w_i$.
\end{enumerate}
Each feature string is mapped to two deterministic row indices in $\{1, \dots, 2^{15}-1\}$ (row 0 is reserved for padding) using a single fast hash function with two fixed seeds, in the spirit of feature hashing and hash embeddings \citep{weinberger2009hashing,svenstrup2017hash}. Crucially, the hash function acts strictly as a stateless address calculator: it stores no parameters and requires zero vocabulary files on disk. The token's 32-dimensional embedding $v_i \in \mathbb{R}^{32}$ is obtained by looking up and summing the $\le 12$ corresponding rows of the shared embedding table $E \in \mathbb{R}^{2^{15} \times 32}$.

Given the sequence of token representations $(v_1, \dots, v_L)$, three parallel neural branches extract complementary linguistic signals:
\begin{itemize}
    \item \textbf{BiLSTM with attention pooling:} A single-layer bidirectional LSTM (48 hidden units per direction, 96 total) followed by learned attention pooling captures word order, negation, and compositional phrase structure.
    \item \textbf{Static mean path:} The unweighted average $\bar{v} = \frac{1}{L}\sum_{i=1}^L v_i$ bypasses recurrent mixing (mirroring fastText-style linear encoders, \citealp{joulin2017fasttext}), providing an uncorrupted lexical shortcut for words that appear in unseen domains.
    \item \textbf{Character CNN:} Parallel 1D convolutions over character sequences (kernel widths 3, 5, and 7, with 32 filters each) followed by global max pooling capture morphological prefixes/suffixes and spelling or transcription corruptions.
\end{itemize}
The outputs of all three branches are concatenated, linearly projected to $d = 64$ dimensions, and L2-normalized onto the unit hypersphere $\phi(x) \in \mathbb{S}^{63}$. The entire shared encoder has 1,113,201 parameters; counted at one byte per weight (8-bit storage), it occupies \textbf{1,087\,KB $\approx$ 1.1\,MB}, of which the table $E$ accounts for $32{,}768 \times 32 = 1{,}048{,}576$ bytes and the neural backbone (BiLSTM, attention, character CNN and output projection) for 64,625 parameters ($\approx$63\,KB). All accuracies in this paper are measured with full-precision weights; the 8-bit figure is a storage estimate (Section~\ref{sec:setup}). Our per-task \asl{} baseline uses the exact same BiLSTM and character CNN design with a task-specific word vocabulary and no static path.

\subsection{Three-Stage Lifecycle of the Hashed Table $E$}

In a standard hashed network, $E$ is initialized with small random numbers. While adequate when every test word appears frequently during training, random initialization fails when adding a brand-new domain in few-shot mode: any hash bucket not updated during training remains random noise. To prevent this, table $E$ progresses through three explicit stages:

\paragraph{Stage 1: Closed-form pre-filling via damped LSQR (before training).}
We take the top 40,000 frequent English words from \texttt{wordfreq} \citep{speer2022wordfreq} and encode each isolated word using the pretrained \texttt{all-MiniLM-L6-v2} sentence transformer \citep{wang2020minilm,reimers2019sentence}. Applying PCA reduces these 384-dimensional teacher embeddings to 32 dimensions, yielding a target matrix $Y \in \mathbb{R}^{40\text{k} \times 32}$. Next, we pass the same 40,000 words through our fixed two-seed feature hasher to build a sparse hit-count matrix $A \in \mathbb{R}^{40\text{k} \times 2^{15}}$, where entry $A_{i,r}$ counts how many features of word $i$ hash to row $r$ (over 99.96\% of entries are zero).

Generalizing the static-distillation principle of Model2Vec \citep{tulkens2024model2vec} from one-row-per-word tables to shared hash buckets, we solve for the unknown table $E$ via damped sparse least squares:
\begin{equation}
    \min_{E \in \mathbb{R}^{2^{15}\times 32}} \; \|AE - Y\|_F^2 + \lambda_{\text{lsqr}} \|E\|_F^2,
    \label{eq:lsqr}
\end{equation}
using iterative LSQR \citep{paige1982lsqr} ($\lambda_{\text{lsqr}} = 0.3$, $\le 200$ iterations, completing in $\sim$10 seconds on CPU). Before solving, every target row of $Y$ is unit-normalized and scaled to the L2 norm that a word's summed rows would have under the standard random initialization, so the pre-filled table has the same scale as a randomly initialized one. Because 40,000 words share 32,768 rows, reconstruction is approximate rather than exact, achieving a mean cosine similarity of \textbf{0.90} against $Y$ at $2^{15}$ rows compared to \textbf{0.74} at $2^{14}$ rows---directly motivating our choice of $2^{15}$ rows.

\paragraph{Stage 2: Sparse gradient refinement (during training).}
Once pre-filled, $E$ serves as the trainable embedding layer of $\phi(x)$. On each training step, backpropagation computes gradients only for the subset of rows looked up by tokens in the active batch (typically several thousand rows per step), refining them to balance task discrimination and teacher alignment. Rows corresponding to rare words absent from the training batches receive zero gradient and preserve their Stage 1 LSQR initialization (up to the negligible effect of weight decay).

\paragraph{Stage 3: Permanent freezing (on-device).}
After multi-task training finishes, the encoder is frozen. On device it would be stored with 8-bit weights; all storage figures in this paper assume one byte per weight, while all accuracies are measured at full precision (we did not evaluate a quantized model; see Limitations). Because no weights inside $\phi(x)$ change after deployment, adding future tasks cannot cause catastrophic forgetting on existing tasks.

\subsection{Joint Multi-Task Training and Two-Stream Distillation}

During server-side training, we jointly optimize the shared encoder $\phi(x)$ alongside a bank of trainable task projections $\{W_t \in \mathbb{R}^{64 \times 16}\}_{t=1}^T$ for the $T$ base tasks.

\paragraph{Hard-negative task batches.}
At each step, we sample one base task $t$ with probability proportional to $n_t^{0.5}$ (preventing large datasets such as Sentiment140 from drowning out smaller intent datasets) and construct a task-homogeneous batch $\mathcal{B}_t$ of 128 examples. Following \asl{}, 80\% of each batch is sampled from a small subset of $k$-means clusters computed over MiniLM teacher embeddings so that negative pairs share surface topic words and force the metric to capture fine-grained task nuance. Projecting onto task $t$'s subspace $z_i = W_t^\top \phi(x_i) \in \mathbb{R}^{16}$, we minimize the supervised contrastive loss \citep{khosla2020supcon} with temperature $\tau = 0.07$:
\begin{equation}
\begin{split}
    \mathcal{L}_{\text{SupCon}}(\mathcal{B}_t; W_t) = -\frac{1}{|\mathcal{B}_t|} \sum_{i \in \mathcal{B}_t} \frac{1}{|P(i)|} \sum_{p \in P(i)} \\
    \log \frac{\exp(\cos(z_i, z_p)/\tau)}{\sum_{a \neq i} \exp(\cos(z_i, z_a)/\tau)},
\end{split}
\end{equation}
where $P(i)$ denotes same-class positives in $\mathcal{B}_t$. Multi-label tasks (Jigsaw) sample one active label column per step, while sentence-pair tasks (QQP) apply a binary cross-entropy loss over $\cos(z_i, z'_i)$.

\paragraph{Two-stream vocabulary distillation.}
Optimizing $\mathcal{L}_{\text{SupCon}}$ alone quickly distorts hashed rows to fit only the $T$ base tasks. To keep the shared representation anchored to general English semantics, we attach a training-only linear adapter $H \in \mathbb{R}^{384 \times 64}$ that maps student embeddings $\phi(x)$ into the 384-dimensional space of the frozen MiniLM teacher $e(x)$. On every training step, we minimize cosine distillation loss across two batches of 128 texts each:
\begin{enumerate}
    \item \textbf{Task-text stream ($\mathcal{B}_t$):} The current 128 task utterances, helping the 1.1\,MB student absorb subtle semantic cues (such as sarcasm or implicit sentiment) beyond hard class labels.
    \item \textbf{General-corpus stream ($\mathcal{B}_{\text{gen}}$):} 128 unlabeled English texts sampled evenly across three granularities: (i) the 40k frequent words (preserving unigram rows), (ii) 120k random 2--5-word spans from WikiText-103 \citep{merity2017pointer} (preserving bigram hashes and local composition), and (iii) 120k full WikiText-103 sentences of 4--40 words (preserving BiLSTM and attention pooling behavior).
\end{enumerate}
The total training objective at each step is:
\begin{equation}
\begin{split}
    \mathcal{L} = &\;\mathcal{L}_{\text{SupCon}}(\mathcal{B}_t; W_t) \\
    &+ \sum_{\mathcal{B} \in \{\mathcal{B}_t, \mathcal{B}_{\text{gen}}\}} \frac{2.0}{|\mathcal{B}|} \sum_{x \in \mathcal{B}} \Bigl(1 - \cos\!\bigl(H\phi(x),\, e(x)\bigr)\Bigr).
\end{split}
\label{eq:distill}
\end{equation}
For the sentence-pair task (QQP) the SupCon term is replaced by the binary cross-entropy term and no task-text distillation is applied to that batch. No labels and no sentences from any evaluation dataset ever enter $\mathcal{B}_{\text{gen}}$. Once training concludes, both the MiniLM teacher and adapter $H$ are discarded, adding zero bytes to the deployed model.

\subsection{Closed-Form Task Adaptation (\emph{Whiten-PCA})}

Suppose a user or developer introduces a brand-new $C$-class task with $k$ labelled examples per class ($N = kC$ total shots; $k = 20$ in our experiments, or all available examples for classes with fewer than 20). Rather than running backpropagation, we pass the $N$ support texts through the frozen encoder once to obtain unit vectors $\{x_i \mapsto \phi(x_i) \in \mathbb{R}^{64}\}_{i=1}^N$ and compute the per-class centroids $\bar{z}_c = \frac{1}{k}\sum_{i \in \mathcal{C}_c} \phi(x_i)$ and the support mean $\bar{z} = \frac{1}{N}\sum_{i=1}^N \phi(x_i)$.

\paragraph{Geometric intuition.}
Running standard PCA directly on $\{\phi(x_i)\}$ fails in the low-shot regime because the top principal components reflect directions of high \emph{within-class} variance---such as utterance length, punctuation, or speaker phrasing---rather than class boundaries. Our two-step \emph{whiten-PCA} procedure, closely related to regularized linear discriminant analysis, reverses this priority:
\begin{enumerate}
    \item \textbf{Whiten intra-class nuisance variance:} We estimate the $64 \times 64$ pooled within-class covariance from the residuals $\phi(x_i) - \bar{z}_c$ of all classes together, stabilized via analytical Ledoit--Wolf shrinkage \citep{ledoit2004well}, to obtain $\tilde{\Sigma}_W$ (with $N = 40$ support points in 64 dimensions for a binary task, the unshrunk estimate is singular). Multiplying by $\tilde{\Sigma}_W^{-1/2}$ approximately whitens the pooled within-class scatter, down-weighting directions of high within-class variability.
    \item \textbf{Extract between-class signal via PCA:} We take the top $r = 16$ eigenvectors $U_{16} \in \mathbb{R}^{64 \times 16}$ of the total scatter of the whitened support set $\{\tilde{\Sigma}_W^{-1/2}(\phi(x_i) - \bar{z})\}_{i=1}^N$. With the pooled within-class variability flattened, the leading principal components of the whitened support set are dominated by between-class spread; this is the sense in which the procedure is ``PCA after whitening'' rather than LDA proper. The rank is fixed at $r = 16$ for every task; for 91-class SLURP, where $C > r$, we additionally report the un-reduced variant $W_t = \tilde{\Sigma}_W^{-1/2}$ (rank 64, Table~\ref{tab:fewshot}).
\end{enumerate}

Composing both steps yields a single $64 \times 16$ projection matrix and $C$ class prototypes:
\begin{equation}
\begin{aligned}
    W_t &= \tilde{\Sigma}_W^{-1/2} U_{16} \in \mathbb{R}^{64 \times 16}, \\
    u_i &= \operatorname{normalize}\bigl(W_t^\top(\phi(x_i) - \bar{z})\bigr), \\
    p_{t,c} &= \operatorname{normalize}\Bigl(\tfrac{1}{k}\textstyle\sum_{i \in \mathcal{C}_c} u_i\Bigr) \in \mathbb{R}^{16}.
\end{aligned}
\label{eq:whitenpca}
\end{equation}
At inference time, a query utterance $x$ is encoded once into $\phi(x)$ and assigned to $\arg\max_{c} \cos(W_t^\top (\phi(x) - \bar{z}),\, p_{t,c})$, i.e., a nearest-prototype rule \citep{snell2017prototypical} in the task subspace; the query is centred with the same support mean, which is stored as the 16-d offset $W_t^\top \bar{z}$. Computing Eq.~\eqref{eq:whitenpca} requires only a single $64 \times 64$ eigendecomposition (about a millisecond with NumPy on a laptop CPU; we did not benchmark it on a phone) and adds \textbf{$64 \times 16 = 1,024$\,bytes (1\,KB)} for $W_t$, 16\,bytes for the offset, plus \textbf{$16C$\,bytes} for prototypes (at one byte per value). Seen tasks need no offset, since their trained $W_t$ act on uncentred embeddings. Note that pure whitening ($U = I$) and the raw frozen space ($W_t = I$) arise as special cases. For comparison, we also evaluate L2-regularized logistic regression (LR) fit on the same frozen 64-d shot embeddings.

\subsection{ASR-Invariance Alignment for Spoken Tasks}
\label{sec:asr}

When text classifiers are driven by an on-device automatic speech recognition (ASR) front-end, transcription substitutions and deletions distort word unigrams and bigrams. For spoken tasks, we augment training with paired clean transcripts $x_{\text{gold}}$ and noisy ASR hypotheses $x_{\text{asr}}$, adding a symmetric InfoNCE alignment term that pulls $\phi(x_{\text{gold}})$ and $\phi(x_{\text{asr}})$ together on the hypersphere while supplying $x_{\text{asr}}$ as additional positive views inside $\mathcal{L}_{\text{SupCon}}$. For text-only benchmarks, where no recordings exist, the same term is applied to pairs of clean and synthetically corrupted training sentences (Section~\ref{sec:setup}).

\section{Experimental Setup}
\label{sec:setup}

\paragraph{Datasets.}
We evaluate on all eight publicly available text classification benchmarks from \asl{}:
\begin{itemize}
    \item \textbf{Intent detection:} SNIPS \citep{coucke2018snips} (7 intents) and ATIS \citep{hemphill1990atis} (collapsed to its 8 most frequent primary intents following \asl{}).
    \item \textbf{Spam, topic, and sentiment:} SMS Spam \citep{almeida2011sms} (binary), AG\,News \citep{zhang2015character} (4 news topics), IMDB \citep{maas2011imdb} (binary movie reviews), and Sentiment140 \citep{go2009sentiment140} (200k training tweets and 20k test tweets, both sampled from the 1.6M-tweet distant-supervision corpus).
    \item \textbf{Multi-label and sentence-pair tasks:} Jigsaw Toxic Comment \citep{jigsaw2018kaggle} (6 toxicity labels, evaluated by macro ROC-AUC) and Quora Question Pairs (QQP, evaluated on the GLUE validation split, \citealp{wang2019glue}).
\end{itemize}
For spoken intent classification, we use SLURP \citep{bastianelli2020slurp} (91 intents, 11,514 training utterances, 13,073 evaluated test recordings) transcribed with Whisper \texttt{tiny.en} \citep{radford2023whisper}, which yields a mean utterance-level WER of 43\%; 6k training recordings provide the gold--ASR invariance pairs. The same Whisper model transcribes training and test recordings. Full dataset preprocessing details are documented in Appendix~\ref{app:data}.

\paragraph{Evaluation Protocols.}
\begin{itemize}
    \item \textbf{Seen tasks (Table~\ref{tab:seen}):} Per-task \asl{} models are trained for 8,000 steps each; the single shared \cnm{} encoder is trained jointly for 32,000 steps across all eight datasets. Following \asl{}, inference uses 20 exemplars per class (averaged into prototypes for \cnm{}), reporting mean performance over 5 random exemplar draws. For QQP, the cosine decision threshold is calibrated on 20 labelled training pairs per class.
    \item \textbf{Unseen tasks (Table~\ref{tab:fewshot}):} Using leave-one-task-out evaluation, the shared encoder trains for 32,000 steps on seven base tasks, and the held-out task's metric $W_t$ is solved in closed form from 20 shots per class (for SLURP, 33 of the 91 intents have fewer than 20 training utterances, so all of their examples are used, 1,312 shots in total). We report mean~$\pm$~standard deviation across 10 random support draws.
    \item \textbf{Speech robustness (Table~\ref{tab:speech}):} A shared encoder is trained on SNIPS, ATIS, SMS Spam, AG\,News and SLURP (SLURP enters as a fully supervised base task), once without and once with the invariance objective of Section~\ref{sec:asr}. We evaluate SLURP intent accuracy on clean gold transcripts versus Whisper \texttt{tiny.en} hypotheses overall and stratified by utterance-level WER bands, alongside the four text benchmarks evaluated on test sets corrupted with 40\% synthetic word-level noise. For the invariance variant, the text-task training pairs are generated with the \emph{same} synthetic noise process at 30\% WER, so the synthetic columns are a matched-augmentation test rather than an out-of-distribution one (Section~\ref{sec:limitations}). Class prototypes in this experiment are computed from the full training split; prototypes from 20 exemplars per class change the \cnm{} results by at most 0.2 points and the \asl{} results by at most 1.5 points.
\end{itemize}

\paragraph{Baselines and Storage Accounting.}
On full training data, we benchmark against TF-IDF (1--2-grams) + logistic regression and NB-SVM \citep{wang2012baselines} in its logistic-regression form (NB-weighted features + LR). In the 20-shot regime, we compare against TF-IDF+LR, a per-task \asl{} model trained strictly on the 20 shots per class (\asl{}@20; at most 1,500 steps, 3 draws), and \texttt{potion-base-8M} \citep{tulkens2024model2vec}---a 7.5\,MB static embedding distilled from a sentence transformer---paired with LR. All neural footprints are counted at one byte per weight (8-bit storage), and \asl{} exemplars at 16 bytes each as in the original report; all accuracies are measured with full-precision weights, i.e., we did not evaluate quantized models. TF-IDF storage is \emph{estimated} as the fitted vocabulary strings plus a $|V| \times C$ weight matrix at one byte per weight, where $|V|$ is the fitted 1--2-gram vocabulary (capped at 200k features); this ranges from well under 1\,MB for the small intent datasets to about 3\,MB for SLURP ($|V| = 29$k, $C = 91$), and unlike \cnm{}'s projections it cannot be shared across tasks.

\begin{table*}[t]
\centering\small
\setlength{\tabcolsep}{5pt}
\resizebox{\textwidth}{!}{%
\begin{tabular}{lcccccc@{\hskip 8pt}c}
\toprule
Task (metric) & \asl{} paper & \asl{} ours & \cnm{} shared & TF-IDF & NB-SVM & & KB/task: \asl{} / \cnm{} \\
\midrule
SNIPS (acc)        & 98.21 & 96.00 & \textbf{97.20} & 97.00 & 97.00 & & 202 / 1.1 \\
ATIS (acc)         & 97.62 & \textbf{98.89} & 98.77 & 97.05 & 97.05 & & 82 / 1.1 \\
SMS Spam (acc / F1) & \textbf{99.28} / 97.50 & \textbf{99.28} / 98.42 & 98.92 / 97.63 & 98.56 / 96.77 & 99.10 / 98.02 & & 184 / 1.0 \\
AG News (acc)      & 91.12 & 89.58 & 92.32 & \textbf{92.33} & \textbf{92.33} & & 1460 / 1.1 \\
IMDB (acc)         & 88.68 & 85.25 & 86.91 & \textbf{90.45} & 90.04 & & 1596 / 1.0 \\
Sentiment140 (acc) & 80.22 & 79.61 & 80.42 & \textbf{80.52} & 80.44 & & 1516 / 1.0 \\
Jigsaw (AUC)       & 94.20 & 95.99 & 96.98 & \textbf{97.59} & 97.16 & & 1626 / 1.1 \\
QQP (acc)          & \textbf{82.77} & 75.14 & 78.53 & 82.44 & 82.44 & & 1294 / 1.0 \\
\midrule
mean of 7 classif. & 92.76 & 92.09 & \textbf{93.07} & 93.36 & 93.30 & & \textbf{7960 / 1096 total} \\
\bottomrule
\end{tabular}%
}
\caption{Seen tasks trained on full splits and evaluated with 20 exemplars per class (standard deviation across the 5 draws $\le$0.3 for every cell). One 1.1\,MB shared \cnm{} encoder vs.\ eight separate per-task \asl{} models (our reimplementation; published numbers from \citealp{ghosh2026anysimlite}). The mean is over the seven classification benchmarks (QQP excluded) and uses accuracy for SMS Spam; the QQP threshold is calibrated on 20 labelled training pairs per class. Last column: storage per task at one byte per weight, with total storage across all eight tasks in the bottom row. Classical lexical baselines win or tie on the four larger datasets.}
\label{tab:seen}
\end{table*}

\section{Results and Analysis}

\subsection{One Shared Encoder Matches Eight Task-Specific Models}

\begin{figure}[t]
\centering
\includegraphics[width=\columnwidth]{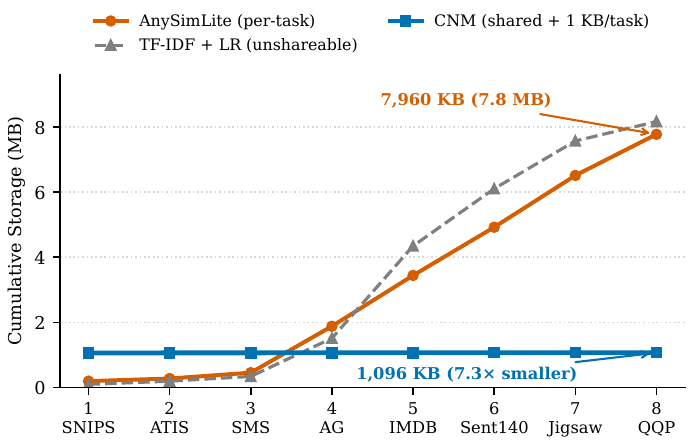}
\caption{Cumulative on-device storage as tasks are added sequentially from Table~\ref{tab:seen}. \cnm{} maintains a nearly flat footprint (1,096\,KB total across all eight benchmarks), whereas per-task \asl{} models (measured) and unshareable TF-IDF models (a conservative estimate, Section~\ref{sec:setup}) scale linearly to roughly 8\,MB.}
\label{fig:storage}
\end{figure}

Table~\ref{tab:seen} compares our single shared \cnm{} encoder against eight separate \asl{} models and lexical baselines. Our \asl{} reimplementation tracks the published numbers within one point on average (92.09 vs.\ 92.76 across the seven classification benchmarks; QQP is lower and Jigsaw higher). Remarkably, the single shared \cnm{} encoder outperforms our per-task \asl{} models on 6 of 8 tasks (staying within 0.8 points on ATIS and SMS Spam) and surpasses the \emph{published} per-task average (93.07 vs.\ 92.76), while reducing total on-device storage across all eight tasks from \textbf{7,960\,KB down to 1,096\,KB}---a \textbf{$7.3\times$ memory reduction} (Figure~\ref{fig:storage}).

Two secondary patterns merit attention:
\begin{itemize}
    \item \textbf{Sentence-pair matching (QQP):} QQP shows the largest gap to the published per-task \asl{} score (78.53 vs.\ 82.77), reflecting the difficulty of compressing fine-grained cross-sentence alignment into a single 16-dimensional linear projection without cross-attention; \cnm{} also trails the published numbers on SNIPS, IMDB and SMS Spam by 0.4--1.8 points while exceeding them on the other four tasks.
    \item \textbf{Lexical baseline audit:} Simple TF-IDF+LR provides a sobering benchmark: it ties or beats both compact neural models---as well as the published \asl{} figures---on AG\,News, IMDB, Sentiment140, and Jigsaw (93.36 vs.\ 93.07 mean). However, TF-IDF stores on the order of a megabyte or more of unshareable vocabulary and weights per large task (our estimate, Section~\ref{sec:setup}), whereas \cnm{} adds each task in 1.0--1.1\,KB.
\end{itemize}

\begin{table}[t]
\centering\scriptsize
\setlength{\tabcolsep}{2.2pt}
\resizebox{\columnwidth}{!}{%
\begin{tabular}{lccccc}
\toprule
Held-out & \cnm{} cf & \cnm{} LR & TF-IDF & \asl{}@20 & potion \\
\midrule
SNIPS   & 87.2{\tiny$\pm$1.1} & 86.8 & \textbf{92.3} & 84.9 & 89.4 \\
ATIS    & 64.6{\tiny$\pm$5.5} & 59.7 & \textbf{78.8} & 77.9 & 59.3 \\
SMS     & 93.9{\tiny$\pm$2.7} & 93.3 & 81.7 & 82.4 & \textbf{95.0} \\
AG News & 75.3{\tiny$\pm$0.8} & 76.3 & 62.7 & 38.0 & \textbf{81.3} \\
IMDB    & 66.4{\tiny$\pm$2.8} & 67.1 & 67.1 & 55.2 & \textbf{78.8} \\
SLURP   & 48.8{\tiny$\pm$0.9} & 52.9 & 60.6 & 10.8 & \textbf{68.5} \\
\midrule
mean    & 72.7 & 72.7 & 73.9 & 58.2 & \textbf{78.7} \\
bytes/task & \textbf{1.1\,K}$^\ddagger$ & 0.1--5.9\,K & 0.01--0.6\,M$^\S$ & $\approx$0.1\,M & 0.3--23\,K$^\dagger$ \\
\bottomrule
\end{tabular}%
}
\caption{Unseen tasks, 20 shots per class, accuracy (mean~$\pm$~std over 10 support draws). \cnm{} cf = closed-form metric (rank-16 \emph{whiten-PCA}; for 91-class SLURP the un-reduced whitening variant is shown, rank-16 gives 43.3), \cnm{} LR = logistic regression on the same 64-d shot embeddings; \asl{}@20 = a per-task \asl{} model trained strictly on the 20 shots (3 draws); potion = \texttt{potion-base-8M} + LR (single draw). Storage per task at one byte per value: $^\ddagger$1\,KB projection + 16\,B offset + $16C$\,B prototypes ($\approx$10\,KB for the un-reduced SLURP variant); $^\S$estimated from the fitted 20-shot vocabulary; $^\dagger$plus a 7.5\,MB shared model, whereas \cnm{}'s shared encoder is 1.1\,MB.}
\label{tab:fewshot}
\end{table}

\subsection{Closed-Form Task Addition from 20 Shots}

Table~\ref{tab:fewshot} evaluates leave-one-task-out adaptation where the held-out task is completely unseen during encoder training and must be learned from 20 shots per class. Closed-form \cnm{} (\cnm{} cf) achieves \textbf{72.7\%} mean accuracy across the six held-out benchmarks---within 1.2 points of a TF-IDF classifier trained on the exact same shots (73.9\%; TF-IDF wins four of the six tasks), outperforming a per-task \asl{} model trained from scratch on those shots by \textbf{14.5 points} (58.2\%), and trailing \texttt{potion-base-8M}+LR by 6.0 points despite using a $7\times$ smaller shared backbone.

Examining individual datasets reveals a clear, interpretable division of strengths:
\begin{itemize}
    \item \textbf{Semantic generalization vs.\ exact keywords:} \cnm{} substantially outperforms TF-IDF where topical or semantic abstraction matters more than exact surface word overlap, gaining \textbf{+12.2 points} on SMS Spam (93.9 vs.\ 81.7) and \textbf{+12.6 points} on AG\,News (75.3 vs.\ 62.7). Conversely, TF-IDF leads on SNIPS, ATIS and SLURP, where narrow slot keywords (e.g., ``flight'', ``playlist'') determine the intent; on IMDB, TF-IDF reaches 67.1\% and closed-form \cnm{} 66.4\%, within the $\pm$2.8-point draw-to-draw spread.
    \item \textbf{Metric rank and class cardinality:} On 91-class SLURP, compressing into a fixed rank-16 subspace bottlenecks class separation: rank-16 \emph{whiten-PCA} reaches only 43.3\%, whereas un-reduced 64-d whitening (48.8\%, the value shown in Table~\ref{tab:fewshot}) and full-rank LR (52.9\%) recover 5.5 and 9.5 points, suggesting that projection rank should scale with class count $C$.
    \item \textbf{Class imbalance:} ATIS test queries are heavily skewed toward a single majority intent (79\% of the 814 test queries after the 8-intent reduction), which balanced 20-shot prototypes cannot exploit; evaluated via macro-F1, \cnm{} scores 51 versus 62 for TF-IDF.
    \item \textbf{No systematic penalty for closed-form solving:} Fitting iterative logistic regression on the frozen 64-d embeddings (\cnm{} LR) yields the same mean accuracy as analytical \emph{whiten-PCA} (72.7 vs.\ 72.7), although individual tasks differ by up to 5 points in either direction (ATIS favours \emph{whiten-PCA} by 4.9, SLURP favours LR by 4.1).
\end{itemize}

\begin{table}[t]
\centering\scriptsize
\setlength{\tabcolsep}{3pt}
\resizebox{\columnwidth}{!}{%
\begin{tabular}{lcc}
\toprule
Variant (2 held-out tasks, 6k steps)   & AG News & SNIPS \\
\midrule
full model ($2^{15}$ rows)             & \textbf{71.9} / \textbf{74.5} & 84.4 / 84.0 \\
\; $2^{14}$ rows (0.57\,MB)            & 67.4 / 68.6 & 84.2 / 83.8 \\
\; $-$ static path                     & 67.9 / 69.5 & 83.9 / 83.0 \\
\; $-$ closed-form table init          & 65.2 / 67.1 & \textbf{86.0} / 83.3 \\
\; $-$ general corpus                  & 48.4 / 47.6 & 81.3 / 80.1 \\
\; prototype A ($2^{14}$, $-$ init, $-$ static) & 59.9 / 62.3 & 83.3 / 80.9 \\
\; prototype B (A, $-$ general, $-$ 3-grams) & 42.8 / 42.8 & 78.5 / 75.2 \\
\midrule
TF-IDF / potion @ 20 shots             & 62.1 / 81.3 & 92.5 / 89.4 \\
\bottomrule
\end{tabular}%
}
\caption{Few-shot ablation on two held-out development tasks (20 shots per class, 5 support draws; closed-form / LR accuracy). Removing general-English distillation costs 23.5 points on unseen-topic AG\,News; closed-form LSQR initialization and the static mean path add 6.7 and 4.0 points, respectively (one-at-a-time removals, so the contributions are not additive). Prototypes A and B are earlier versions of the encoder evaluated on the same two held-out tasks; B is the naive hashed encoder of Section~1. The TF-IDF and potion references differ slightly from Table~\ref{tab:fewshot} because they use 5 rather than 10 draws.}
\label{tab:abl}
\end{table}

\subsection{Ablation Study: What Enables Unseen-Domain Transfer?}

\begin{figure}[t]
\centering
\includegraphics[width=\columnwidth]{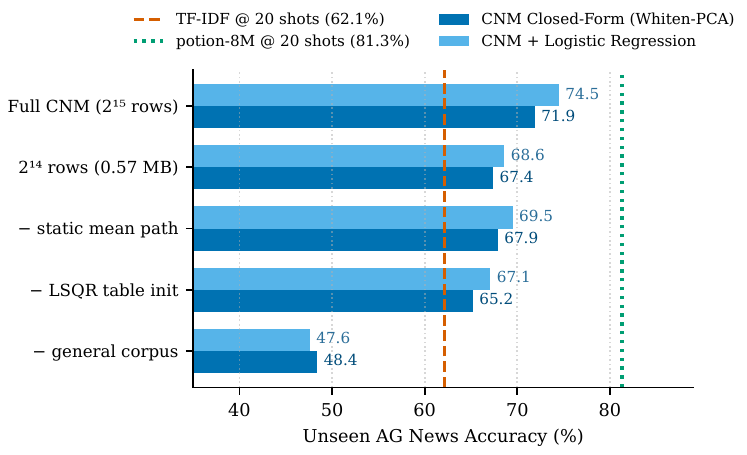}
\caption{Impact of ablating each vocabulary-transfer component on unseen 20-shot AG\,News accuracy (Table~\ref{tab:abl}). General-corpus distillation (+23.5 points), closed-form LSQR initialization (+6.7 points), and the static mean pathway (+4.0 points) together lift \cnm{} well past the 20-shot TF-IDF baseline.}
\label{fig:abl}
\end{figure}

Table~\ref{tab:abl} and Figure~\ref{fig:abl} isolate the contribution of each architectural and distillation ingredient on our two development held-out tasks: AG\,News (testing unseen domain vocabulary) and SNIPS (testing keyword-driven intents).
\begin{itemize}
    \item \textbf{General-corpus distillation is essential:} Removing the unlabeled general-English distillation stream causes unseen AG\,News accuracy to collapse by \textbf{23.5 points} (71.9\% $\to$ 48.4\%), proving that task-only training leaves unseen topic words unmapped.
    \item \textbf{LSQR initialization and static path both matter:} Removing closed-form LSQR pre-filling costs \textbf{6.7 points} (71.9\% $\to$ 65.2\%) and removing the static mean-of-word-vectors path costs \textbf{4.0 points} (71.9\% $\to$ 67.9\%); the static path lets pre-filled lexical embeddings reach the final representation without being scrambled by the recurrent layer.
    \item \textbf{Hash table capacity:} Halving table $E$ from $2^{15}$ rows (1.1\,MB) to $2^{14}$ rows (0.57\,MB) lowers AG\,News accuracy by 4.5 points (71.9\% $\to$ 67.4\%), mirroring the drop in least-squares word-vector fit from 0.90 to 0.74.
    \item \textbf{Keyword tasks are insensitive:} SNIPS relies on common command verbs already present in base tasks and therefore remains stable across ablations (81.3--86.0\%).
\end{itemize}
Additional ablations on the eight seen tasks (metric rank, embedding dimension $d$, and distillation type) are provided in Appendix~\ref{app:abl}.

\begin{table*}[t]
\centering\small
\setlength{\tabcolsep}{4.5pt}
\resizebox{\textwidth}{!}{%
\begin{tabular}{lcccccc@{\hskip 12pt}ccccc}
\toprule
 & \multicolumn{6}{c}{SLURP, 91 intents, real speech (Whisper \texttt{tiny.en}, mean utt.\ WER 43\%)} & \multicolumn{5}{c}{Synthetic noise, 40\% WER (text tasks)$^{*}$} \\
\cmidrule(lr){2-7}\cmidrule(lr){8-12}
Model & gold & ASR & $\Delta$ & WER$\le$.2 & .2--.5 & $>$.5 & SNIPS & ATIS & SMS & AG & mean $\Delta$ \\
\midrule
\cnm{}                 & 78.6 & 51.7 & $-$26.9 & 68.7 & 51.3 & 21.8 & 85.9 & 89.8 & 98.4 & 84.0 & $-$7.0 \\
\cnm{} + invariance    & 79.0 & 54.3 & $-$24.7 & 70.1 & 54.9 & 25.9 & \textbf{91.6} & \textbf{94.1} & 98.4 & 85.6 & $\mathbf{-4.0}$ \\
\asl{} per-task        & 54.5 & 33.3 & $-$21.2 & 41.4 & 32.0 & 12.6 & 86.0 & 93.5 & 98.4 & 82.9 & $-$5.6 \\
TF-IDF + LR            & \textbf{82.0} & \textbf{58.4} & $-$23.5 & 75.6 & 61.9 & 27.8 & 88.7 & 91.5 & 96.1 & \textbf{89.4} & $-$4.8 \\
potion-8M + LR         & 81.7 & 55.4 & $-$26.3 & 70.9 & 55.8 & 25.9 & 83.6 & 88.1 & 97.3 & 83.6 & $-$6.8 \\
\bottomrule
\end{tabular}%
}
\caption{Robustness to speech recognition errors and synthetic noise. The \cnm{} rows are a shared encoder trained on the four text tasks plus SLURP (as a supervised base task); the \cnm{} and \asl{} rows use prototypes from the full training split (20-exemplar prototypes change the \cnm{} rows by $\le$0.2 and the \asl{} row by $\le$1.5 points). Left: SLURP intent accuracy on clean gold transcripts vs.\ Whisper \texttt{tiny.en} transcripts of 13,073 recordings, overall and across utterance-level WER bands (band sizes: WER=0 27\%, omitted; $\le$.2 14\%; .2--.5 28\%; $>$.5 31\%). Right: four text benchmarks evaluated on test sets corrupted with 40\% synthetic word-level noise, reporting noisy accuracy and mean drop ($\Delta$) relative to clean text. $^{*}$Matched augmentation: \cnm{}\,+\,invariance was trained with pairs generated by the same noise process (30\% WER), whereas no other model saw noisy text during training, so this half favours it by construction. The ASR-invariance objective improves \cnm{} across every WER band without degrading clean accuracy.}
\label{tab:speech}
\end{table*}

\subsection{Robustness to Real Speech Recognition Errors}

\begin{figure}[t]
\centering
\includegraphics[width=\columnwidth]{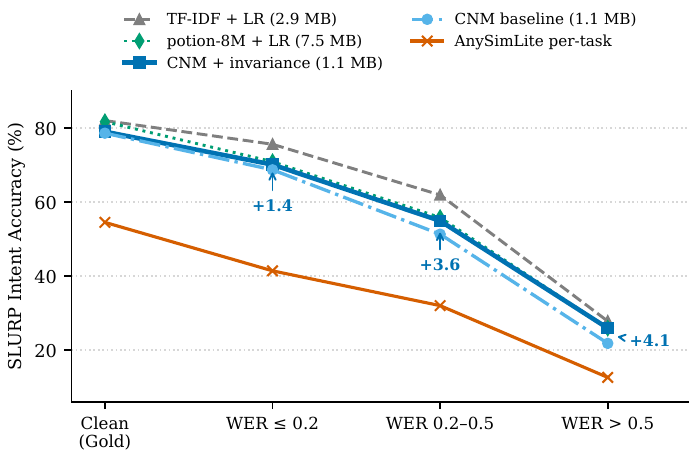}
\caption{SLURP intent classification accuracy across Whisper \texttt{tiny.en} word-error-rate (WER) bands (Table~\ref{tab:speech}). Adding transcript--hypothesis invariance yields monotonically larger gains as speech corruption worsens (+1.4, +3.6, and +4.1 points).}
\label{fig:asr}
\end{figure}

Table~\ref{tab:speech} and Figure~\ref{fig:asr} evaluate spoken-intent robustness on SLURP, where Whisper \texttt{tiny.en} produces a mean utterance-level WER of 43\% and leaves 31\% of test utterances above 50\% WER, reducing accuracy by 21--27 points across all models. Adding the InfoNCE ASR-invariance objective raises \cnm{}'s overall ASR accuracy by \textbf{+2.6 points} (51.7\% $\to$ 54.3\%) while slightly improving clean gold accuracy (78.6\% $\to$ 79.0\%). Crucially, gains widen monotonically as transcription quality degrades: \textbf{+1.4 points} at $\text{WER} \le 0.2$, \textbf{+3.6 points} at $0.2 < \text{WER} \le 0.5$, and \textbf{+4.1 points} at $\text{WER} > 0.5$. Under 40\% synthetic word-level noise on the text benchmarks, gains reach +5.7 on SNIPS and +4.3 on ATIS, yielding the smallest mean drop ($-4.0$ points) of any evaluated system; we stress that this synthetic half is a matched-augmentation test, since the invariance pairs for the text tasks are produced by the same corruption process (Section~\ref{sec:setup}), whereas the SLURP columns measure robustness to real recognition errors.

Two candid observations contextualize these results:
\begin{enumerate}
    \item \textbf{Lexical OOV absorption:} TF-IDF+LR remains strong on SLURP (58.4\% ASR) because its 29k-term vocabulary naturally discards misrecognized out-of-vocabulary words, though at an estimated cost of about 3\,MB for that single task alone.
    \item \textbf{Pairwise convergence on high class counts:} Per-task \asl{} achieves only 54.5\% on clean SLURP. We hypothesize that sampling hard contrastive pairs across 91 classes converges slowly within the 6,000-step per-task budget used in this experiment; we did not test longer budgets.
\end{enumerate}

\section{Discussion and Deployment Guidelines}

Our experiments clarify where \cnm{} fits in the practical design space of on-device NLP:
\begin{itemize}
    \item \textbf{When per-task memory is tightly bounded ($\le 1.5$\,MB total for many tasks):} \cnm{} is the clear choice, delivering multi-task accuracy matching or exceeding eight separate neural models in 1.1\,MB total and enabling instant, training-free task addition in 1\,KB per task.
    \item \textbf{When 8--10\,MB of shared RAM is available and few-shot accuracy is paramount:} Larger static embedding models such as \texttt{potion-base-8M} (7.5\,MB) outperform \cnm{} in 20-shot adaptation (78.7 vs.\ 72.7) thanks to exact unhashed word tables.
    \item \textbf{When only 1--2 tasks are needed and storage is unconstrained:} Classical TF-IDF+LR (roughly 0.1--3\,MB per task by our estimate) remains remarkably competitive on both full-data and keyword-driven few-shot benchmarks and should always be included as a baseline in tiny-NLP evaluations.
\end{itemize}

\section{Limitations}
\label{sec:limitations}

We highlight several limitations of the current study:
\begin{enumerate}
    \item \textbf{Few-shot ceiling and rank bottleneck:} Closed-form \cnm{} trails the $7\times$ larger \texttt{potion-base-8M} model in 20-shot adaptation and lags TF-IDF on keyword-dominated intent tasks. Moreover, fixing the task projection at rank 16 constrains high-cardinality tasks such as 91-class SLURP, where un-reduced 64-d projections perform markedly better; the SLURP entry in Table~\ref{tab:fewshot} is therefore this un-reduced variant, chosen after seeing the rank-16 result.
    \item \textbf{Speech evaluation scope and a matched-noise confound:} Spoken experiments rely on a single ASR front-end (Whisper \texttt{tiny.en}), which transcribes both the training pairs and the test set, and a single dataset (SLURP), on which \cnm{} is trained with full supervision. On the four text benchmarks, the invariance variant is trained with pairs produced by the same synthetic noise process used to corrupt the test sets, while the baselines never see noisy text; the synthetic columns of Table~\ref{tab:speech} therefore favour \cnm{}\,+\,invariance by construction and should not be read as an out-of-distribution robustness result.
    \item \textbf{Storage is estimated, accuracy is measured at full precision:} Every footprint in this paper counts one byte per weight, but all accuracies are measured with full-precision weights; we did not evaluate the shared encoder after 8-bit quantization. TF-IDF footprints are estimates from fitted vocabulary sizes, not measured files.
    \item \textbf{Duplicate messages in SMS Spam:} The SMS Spam corpus contains repeated messages, so roughly 12\% of its test messages also occur verbatim in our training split (the corresponding figures for the official SNIPS and ATIS splits are 3.7\% and 1.5\%). This affects all methods equally but slightly inflates the SMS numbers in Tables~\ref{tab:seen} and~\ref{tab:fewshot}.
    \item \textbf{Baseline reimplementation:} Because the original \asl{} paper omits exact pair-loss, aggregation, and split details, our reimplementation matches its published average within one point (92.09 vs.\ 92.76) but differs on individual tasks; additionally, the proprietary TitleSim dataset was unavailable.
    \item \textbf{Single-seed training and language scope:} All neural training runs use a single random seed per configuration, with standard deviations reported across few-shot support draws rather than training seeds; we did not measure seed-to-seed variance. Finally, all experiments are restricted to English.
\end{enumerate}

\section{Conclusion}

We have shown that a single 1.1\,MB vocabulary-free encoder paired with 1\,KB low-rank task projections can replace a fleet of separate on-device text classifiers at equal or higher average accuracy while cutting storage by $7\times$. By pre-filling the shared hash table via damped LSQR against teacher word vectors and distilling a sentence-embedding teacher across frequent words, phrases, and Wikipedia sentences, \cnm{} adds brand-new tasks from 20 shots per class in closed form---coming within about one point of a lexical classifier trained on those shots, without any gradient updates---and gains measurable robustness to ASR errors through transcript--hypothesis invariance. At the same time, our baseline audit underscores that classical TF-IDF classifiers remain difficult to beat whenever per-task memory budgets allow megabytes of sparse linear weights.

\bibliographystyle{plainnat}
\bibliography{cnm}

@inproceedings{ghosh2026anysimlite,
  title     = {{AnySimLite}: A Lightweight Few-Shot Similarity Encoder for On-Device Speech-Adjacent Classification},
  author    = {Ghosh, Sourav and Bhatia, Yash and Goyal, Keshav and Bagri, Sahil Singh and Shariff, Mohamed Akram Ulla and Shanmugam, Saravana Balaji},
  booktitle = {Proc. Interspeech 2026},
  pages     = {6363--6367},
  year      = {2026},
  note      = {arXiv:2606.26452}
}

@misc{tulkens2024model2vec,
  title  = {{Model2Vec}: Fast State-of-the-Art Static Embeddings},
  author = {Tulkens, Stephan and van Dongen, Thomas},
  year   = {2024},
  howpublished = {\url{https://github.com/MinishLab/model2vec}},
  note   = {potion-base-8M: \url{https://huggingface.co/minishlab/potion-base-8M}}
}

@inproceedings{wang2020minilm,
  title     = {{MiniLM}: Deep Self-Attention Distillation for Task-Agnostic Compression of Pre-Trained Transformers},
  author    = {Wang, Wenhui and Wei, Furu and Dong, Li and Bao, Hangbo and Yang, Nan and Zhou, Ming},
  booktitle = {Advances in Neural Information Processing Systems 33},
  year      = {2020}
}

@inproceedings{reimers2019sentence,
  title     = {Sentence-{BERT}: Sentence Embeddings using Siamese {BERT}-Networks},
  author    = {Reimers, Nils and Gurevych, Iryna},
  booktitle = {Proceedings of EMNLP-IJCNLP},
  pages     = {3982--3992},
  year      = {2019}
}

@inproceedings{khosla2020supcon,
  title     = {Supervised Contrastive Learning},
  author    = {Khosla, Prannay and Teterwak, Piotr and Wang, Chen and Sarna, Aaron and Tian, Yonglong and Isola, Phillip and Maschinot, Aaron and Liu, Ce and Krishnan, Dilip},
  booktitle = {Advances in Neural Information Processing Systems 33},
  year      = {2020}
}

@article{ledoit2004well,
  title   = {A well-conditioned estimator for large-dimensional covariance matrices},
  author  = {Ledoit, Olivier and Wolf, Michael},
  journal = {Journal of Multivariate Analysis},
  volume  = {88},
  number  = {2},
  pages   = {365--411},
  year    = {2004}
}

@inproceedings{bastianelli2020slurp,
  title     = {{SLURP}: A Spoken Language Understanding Resource Package},
  author    = {Bastianelli, Emanuele and Vanzo, Andrea and Swietojanski, Pawel and Rieser, Verena},
  booktitle = {Proceedings of EMNLP},
  pages     = {7252--7262},
  year      = {2020}
}

@inproceedings{radford2023whisper,
  title     = {Robust Speech Recognition via Large-Scale Weak Supervision},
  author    = {Radford, Alec and Kim, Jong Wook and Xu, Tao and Brockman, Greg and McLeavey, Christine and Sutskever, Ilya},
  booktitle = {Proceedings of ICML},
  year      = {2023}
}

@inproceedings{wang2012baselines,
  title     = {Baselines and Bigrams: Simple, Good Sentiment and Topic Classification},
  author    = {Wang, Sida and Manning, Christopher D.},
  booktitle = {Proceedings of ACL (Volume 2: Short Papers)},
  pages     = {90--94},
  year      = {2012}
}

@misc{speer2022wordfreq,
  title  = {rspeer/wordfreq: v3.0},
  author = {Speer, Robyn},
  year   = {2022},
  howpublished = {Zenodo},
  doi    = {10.5281/zenodo.7199437}
}

@inproceedings{merity2017pointer,
  title     = {Pointer Sentinel Mixture Models},
  author    = {Merity, Stephen and Xiong, Caiming and Bradbury, James and Socher, Richard},
  booktitle = {Proceedings of ICLR},
  year      = {2017}
}

@inproceedings{weinberger2009hashing,
  title     = {Feature Hashing for Large Scale Multitask Learning},
  author    = {Weinberger, Kilian and Dasgupta, Anirban and Langford, John and Smola, Alex and Attenberg, Josh},
  booktitle = {Proceedings of ICML},
  pages     = {1113--1120},
  year      = {2009}
}

@inproceedings{svenstrup2017hash,
  title     = {Hash Embeddings for Efficient Word Representations},
  author    = {Svenstrup, Dan and Hansen, Jonas Meinertz and Winther, Ole},
  booktitle = {Advances in Neural Information Processing Systems 30},
  year      = {2017}
}

@inproceedings{joulin2017fasttext,
  title     = {Bag of Tricks for Efficient Text Classification},
  author    = {Joulin, Armand and Grave, Edouard and Bojanowski, Piotr and Mikolov, Tomas},
  booktitle = {Proceedings of EACL (Volume 2: Short Papers)},
  pages     = {427--431},
  year      = {2017}
}

@inproceedings{snell2017prototypical,
  title     = {Prototypical Networks for Few-shot Learning},
  author    = {Snell, Jake and Swersky, Kevin and Zemel, Richard},
  booktitle = {Advances in Neural Information Processing Systems 30},
  year      = {2017}
}

@inproceedings{zhang2015character,
  title     = {Character-level Convolutional Networks for Text Classification},
  author    = {Zhang, Xiang and Zhao, Junbo and LeCun, Yann},
  booktitle = {Advances in Neural Information Processing Systems 28},
  year      = {2015}
}

@inproceedings{maas2011imdb,
  title     = {Learning Word Vectors for Sentiment Analysis},
  author    = {Maas, Andrew L. and Daly, Raymond E. and Pham, Peter T. and Huang, Dan and Ng, Andrew Y. and Potts, Christopher},
  booktitle = {Proceedings of ACL},
  pages     = {142--150},
  year      = {2011}
}

@misc{coucke2018snips,
  title  = {Snips Voice Platform: an embedded Spoken Language Understanding system for private-by-design voice interfaces},
  author = {Coucke, Alice and Saade, Alaa and Ball, Adrien and Bluche, Th{\'e}odore and Caulier, Alexandre and Leroy, David and Doumouro, Cl{\'e}ment and Gisselbrecht, Thibault and Caltagirone, Francesco and Lavril, Thibaut and Primet, Ma{\"e}l and Dureau, Joseph},
  year   = {2018},
  note   = {arXiv:1805.10190}
}

@inproceedings{hemphill1990atis,
  title     = {The {ATIS} Spoken Language Systems Pilot Corpus},
  author    = {Hemphill, Charles T. and Godfrey, John J. and Doddington, George R.},
  booktitle = {Speech and Natural Language: Proceedings of a Workshop Held at Hidden Valley, Pennsylvania},
  year      = {1990}
}

@inproceedings{almeida2011sms,
  title     = {Contributions to the Study of {SMS} Spam Filtering: New Collection and Results},
  author    = {Almeida, Tiago A. and G{\'o}mez Hidalgo, Jos{\'e} Mar{\'i}a and Yamakami, Akebo},
  booktitle = {Proceedings of the 11th ACM Symposium on Document Engineering},
  pages     = {259--262},
  year      = {2011}
}

@techreport{go2009sentiment140,
  title       = {Twitter Sentiment Classification using Distant Supervision},
  author      = {Go, Alec and Bhayani, Richa and Huang, Lei},
  institution = {Stanford University, CS224N Project Report},
  year        = {2009}
}

@inproceedings{wang2019glue,
  title     = {{GLUE}: A Multi-Task Benchmark and Analysis Platform for Natural Language Understanding},
  author    = {Wang, Alex and Singh, Amanpreet and Michael, Julian and Hill, Felix and Levy, Omer and Bowman, Samuel R.},
  booktitle = {Proceedings of ICLR},
  year      = {2019}
}

@article{paige1982lsqr,
  title   = {{LSQR}: An Algorithm for Sparse Linear Equations and Sparse Least Squares},
  author  = {Paige, Christopher C. and Saunders, Michael A.},
  journal = {ACM Transactions on Mathematical Software},
  volume  = {8},
  number  = {1},
  pages   = {43--71},
  year    = {1982}
}

@inproceedings{loshchilov2019decoupled,
  title     = {Decoupled Weight Decay Regularization},
  author    = {Loshchilov, Ilya and Hutter, Frank},
  booktitle = {Proceedings of ICLR},
  year      = {2019}
}

@misc{jigsaw2018kaggle,
  title        = {Toxic Comment Classification Challenge},
  author       = {{Jigsaw} and {Conversation AI}},
  year         = {2018},
  howpublished = {Kaggle, \url{https://www.kaggle.com/c/jigsaw-toxic-comment-classification-challenge}}
}

\appendix

\section{Hyper-parameters and Compute Budgets}
\label{app:hyper}
\paragraph{Architecture.}
Hashed table $E$: $2^{15}$ rows $\times$ 32 dimensions, 2 deterministic hashes per feature; token features: word unigram, bigram with previous word, and $\le 4$ character 3-grams per word. BiLSTM: 48 hidden units per direction with attention pooling; character CNN: kernel widths 3, 5, and 7 with 32 filters each and global max pooling; static mean path: unweighted average of token embeddings; output projection to $d = 64$ with dropout 0.1 and L2 normalization.

\paragraph{Optimization.}
Optimizer: AdamW \citep{loshchilov2019decoupled} with learning rate $2\times 10^{-3}$, weight decay $10^{-4}$, 5\% linear warm-up followed by cosine decay, batch size 128 (hard-cluster sampling ratio 0.8), gradient clipping at 1.0, and mixed-precision \texttt{fp16} autocast with \texttt{fp32} losses. Loss weights and temperatures: SupCon temperature $\tau = 0.07$, task-text distillation weight 2.0, general-corpus distillation weight 2.0 on 128 texts per step (drawn evenly from words, phrases and sentences), and ASR-invariance InfoNCE weight 0.5 with hypothesis-swap probability 0.5. Teacher model: \texttt{all-MiniLM-L6-v2}.

\paragraph{Closed-form initialization and adaptation.}
Table pre-filling: 32-d PCA of top-40k MiniLM word vectors, each target unit-normalized and scaled to the L2 norm a summed word vector has under the standard random initialization, solved via damped LSQR (\texttt{damp}=0.3, $\le 200$ iterations). Few-shot adaptation: Ledoit--Wolf covariance shrinkage, projection rank 16 (un-reduced whitening reported for SLURP), nearest cosine prototype; LR baseline uses $C = 1$ with at most 2,000 iterations.

\paragraph{Training budgets and hardware.}
Steps: 8,000 per per-task \asl{} model in Table~\ref{tab:seen} (6,000 in Table~\ref{tab:speech}), 32,000 for the shared \cnm{} encoder across all main regimes, and 6,000 for the development ablations in Table~\ref{tab:abl}. All experiments were executed on a single Google Colab T4 GPU (about 0.06\,s per step for the shared encoder); the complete set of tables corresponds to roughly 15--20 GPU-hours including Whisper transcription and teacher embedding.

\section{Seen-Task Ablations}
\label{app:abl}

Table~\ref{tab:seenabl} reports ablations on the seen tasks using an earlier prototype of the encoder (relational rather than feature distillation, $2^{14}$ hash rows, no character 3-grams, and no general-corpus stream), alongside the final model for reference. The earlier base was trained for 64,000 steps and its variants for 32,000 steps, so variant-vs-base differences are confounded with the training budget. With this caveat: reducing the task metric rank from 16 to 4 stays within 0.3 points of the base despite half the budget; distillation is critical for sentiment benchmarks (IMDB 81.0 without vs.\ 86.2 with); adding character 3-grams improves four of the six listed benchmarks (ATIS drops by 0.7 and SMS by 0.2) and the mean by 0.7; and expanding the table from $2^{14}$ to $2^{15}$ rows leaves seen-task accuracy essentially unchanged (91.2 vs.\ 91.1, with half the budget) while substantially improving unseen-domain transfer (Table~\ref{tab:abl}).

\begin{table}[h]
\centering\scriptsize
\setlength{\tabcolsep}{2.2pt}
\resizebox{\columnwidth}{!}{%
\begin{tabular}{lccccccc}
\toprule
Variant & steps & SNIPS & ATIS & SMS & AG & IMDB & Sent140 \\
\midrule
final model (Table~\ref{tab:seen}) & 32k & 97.2 & 98.8 & 98.9 & 92.3 & 86.9 & 80.4 \\
\midrule
earlier base ($2^{14}$, rel.\ KD) & 64k & 95.8 & 98.3 & 98.7 & 89.2 & 86.2 & 78.5 \\
\; rank 4   & 32k & 95.9 & 98.0 & 98.9 & 89.8 & 85.5 & 77.1 \\
\; rank 64  & 32k & 94.8 & 96.1 & 98.0 & 89.7 & 86.1 & 77.7 \\
\; $d=32$   & 32k & 94.8 & 96.6 & 98.4 & 88.9 & 85.4 & 77.4 \\
\; $2^{15}$ rows & 32k & 95.9 & 97.5 & 98.9 & 90.5 & 85.9 & 78.3 \\
\; no distillation & 32k & 96.0 & 97.3 & 98.4 & 89.7 & 81.0 & 75.7 \\
\; + char 3-grams & 32k & 96.5 & 97.5 & 98.5 & 91.1 & 87.7 & 79.1 \\
\bottomrule
\end{tabular}%
}
\caption{Seen-task ablations (accuracy, 20 exemplars per class). Mean accuracy over these six single-label tasks: final model 92.4; earlier base 91.1; rank 4 90.9; rank 64 90.4; $d=32$ 90.3; $2^{15}$ rows 91.2; no distillation 89.7; + char 3-grams 91.8. Jigsaw (AUC) and QQP (pair task) are excluded from the mean. The base was trained for 64k steps, the variants for 32k.}
\label{tab:seenabl}
\end{table}

\section{Dataset Splits and Preprocessing}
\label{app:data}
\begin{itemize}
    \item \textbf{SNIPS and ATIS:} Official splits from the MiuLab mirror; ATIS is reduced to its 8 most frequent primary intents following \asl{} (multi-intent labels map to their first intent; queries outside the 8 intents are dropped, leaving 814 of 893 test queries).
    \item \textbf{SMS Spam:} A stratified 10\% test split, then 10\% of the remainder for validation (approximately 81/9/10; random seed 0).
    \item \textbf{AG\,News and IMDB:} Official test splits, with 5\% of the official training split held out for validation.
    \item \textbf{Sentiment140:} 20k test and 5k validation tweets sampled at random from the 1.6M-tweet distant-supervision training corpus; 200k of the remaining tweets are used for training.
    \item \textbf{Jigsaw Toxic Comment:} 6 binary toxicity labels evaluated via mean ROC-AUC on the labelled test set (rows with the $-1$ ``not scored'' label are dropped); 5\% of the training split is held out for validation.
    \item \textbf{QQP:} Official GLUE validation split used as the test set.
    \item \textbf{SLURP:} Official train/devel/test splits of the text annotations (91 intents = scenario\_action pairs); up to 6,000 training recordings and the test recordings from the SLURP release (13,073 with a usable transcript) are transcribed with \texttt{faster-whisper} (\texttt{tiny.en}, greedy decoding), and WER is computed after applying Whisper's English text normalizer.
    \item \textbf{General distillation corpus:} Top-40k ASCII alphabetic English words from \texttt{wordfreq}, paired with WikiText-103 training sentences of 4--40 words (raw tokenization artefacts repaired) and random 2--5-word spans sampled from them.
\end{itemize}

\end{document}